\documentclass[times,preprint,10pt]{elsarticle}
\usepackage[T1]{fontenc}

\usepackage[margin=3cm]{geometry}

\biboptions{numbers,sort&compress}

\usepackage{amsmath}
\usepackage{amssymb}
\usepackage{booktabs}
\usepackage{multirow}
\usepackage{makecell}
\usepackage{graphicx}
\usepackage{algorithm}
\usepackage{algpseudocode}
\usepackage{xspace}
\usepackage{placeins}
\usepackage[hidelinks]{hyperref}
\AddToHook{cmd/elsauthors/before}{\footnotesize}

\myfooter[C]{\normalfont\thepage}

\algnewcommand{\algorithmicinput}{\textbf{Input:}}
\algnewcommand{\Input}{\item[\algorithmicinput]}
\algnewcommand{\algorithmicoutput}{\textbf{Output:}}
\algnewcommand{\Output}{\item[\algorithmicoutput]}

\newcommand{\ours}{I-JA\xspace}
\newcommand{\titta}{TI-TTA\xspace}

\begin{document}

\begin{frontmatter}

\title{\texorpdfstring{\fontsize{14pt}{17pt}\selectfont}{}Task-Interleaved Test-Time Adaptation of Universal Segmentation Models via Image-specific Joint Adaptation}

\author[1,2]{Wei Li}

\author[6]{Hongze Zhu}

\author[3]{Jingyang Zhang}

\author[8]{Junzhi Ning}

\author[4]{Guoan Wang}

\author[7]{Cheng Tang}

\author[9]{Yuxing Chen}

\author[5]{Ming Hu}

\author[10]{Yawen Huang\corref{cor1}}
\ead{yawenhuang@tencent.com}

\author[1,2]{Lixu Gu\corref{cor1}}
\ead{gulixu@sjtu.edu.cn}

\author[6]{Yefeng Zheng}

\affiliation[1]{organization={School of Biomedical Engineering, Shanghai Jiao Tong University},
  city={Shanghai},
  postcode={200240},
  country={China}}

\affiliation[2]{organization={Institute of Medical Robotics, Shanghai Jiao Tong University},
  city={Shanghai},
  postcode={200240},
  country={China}}

\affiliation[6]{organization={Medical Artificial Intelligence Laboratory, Westlake University},
  city={Hangzhou},
  postcode={310030},
  country={China}}

\affiliation[10]{organization={Tencent Jarvis Lab},
  city={Shenzhen},
  postcode={518057},
  country={China}}

\affiliation[5]{organization={Shanghai Artificial Intelligence Laboratory},
  city={Shanghai},
  postcode={200000},
  country={China}}

\affiliation[3]{organization={School of Computer Science and Engineering, Southeast University},
  city={Nanjing},
  postcode={210096},
  country={China}}

\affiliation[8]{organization={Paul G. Allen School of Computer Science \& Engineering, University of Washington},
  city={Seattle},
  statesep={},
  state={WA},
  postcode={98195},
  country={USA}}

\affiliation[4]{organization={Department of Industrial and Systems Engineering, School of Engineering, Rutgers University--New Brunswick},
  addressline={96 Frelinghuysen Road},
  city={Piscataway},
  statesep={},
  state={NJ},
  postcode={08854},
  country={USA}}

\affiliation[7]{organization={University of Chinese Academy of Sciences},
  city={Beijing},
  postcode={100049},
  country={China}}

\affiliation[9]{organization={School of Computer Science, The University of Sydney},
  city={Sydney},
  statesep={},
  state={NSW},
  postcode={2006},
  country={Australia}}

\cortext[cor1]{Corresponding authors: Yawen Huang and Lixu Gu.}

\begin{abstract}
Universal segmentation models exhibit significant potential for diverse tasks that differ in imaging modality and segmentation objective.
Test-time adaptation (TTA) has emerged as a promising solution for adapting a universal model to unseen tasks using unlabeled test data, given high annotation cost.
However, existing TTA methods primarily focus on appearance shift under a fixed segmentation objective and assume that data from each task arrive as complete units.
We investigate a more practical paradigm termed Task-Interleaved Test-Time Adaptation (\titta{}), where test data from heterogeneous segmentation tasks arrive as free-form fragments of arbitrary lengths with random arrival order.
This setting introduces unforeseen concurrent shifts in image appearance and segmentation objective between task fragments.
To mitigate such shifts, we propose Image-specific Joint Adaptation (\ours{}), which learns image-specific appearance- and objective-related representations from incoming images.
We propose Joint Perturbation Consistency Training (JPCT), which acquires appearance- and objective-related representations via appearance- and objective-aware perturbation consistency, mitigating concurrent appearance and objective shifts.
To ensure these representations are tailored to each image, we introduce Image-Specific Prior Adapters (ISPA) to inject appearance and structure priors into the model, enabling it to capture distribution shifts across free-form task fragments and mitigate unforeseen inter-fragment shifts.
Experiments on six segmentation tasks show that \ours{} improves the overall Dice similarity coefficient of the pre-trained universal model from 73.69\% to 85.65\% and outperforms existing TTA methods under such concurrent shifts.

\end{abstract}


\end{frontmatter}

\section{Introduction}
\label{sec:introduction}

In medical image segmentation, there is a growing need for universal models capable of addressing diverse tasks across varying imaging modalities, anatomical regions, and segmentation objectives \citep{ma2024segment,zhang2025generalist,kirillov2023segment,cheng2023sammed2d}.
Training universal models typically requires aggregating large-scale data with high-quality annotations from multiple clinical departments \citep{cheng2023sammed2d}.
However, distribution shift may arise across these departments due to variations in imaging devices, acquisition protocols, and the morphology of patient organs or lesions \citep{liu2020msnet}.
When a universal model is deployed in a department not covered by the training datasets, it may suffer performance degradation due to distribution shift \citep{guan2022domain}.
Test-time adaptation (TTA) \citep{tent} provides a practical solution by adapting a pre-trained universal model to unlabeled test data, as collecting and annotating sufficient data from the target department in advance is time-consuming and labor-intensive.

\begin{figure}[!htb]
  \centering
  \includegraphics[width=0.8\columnwidth]{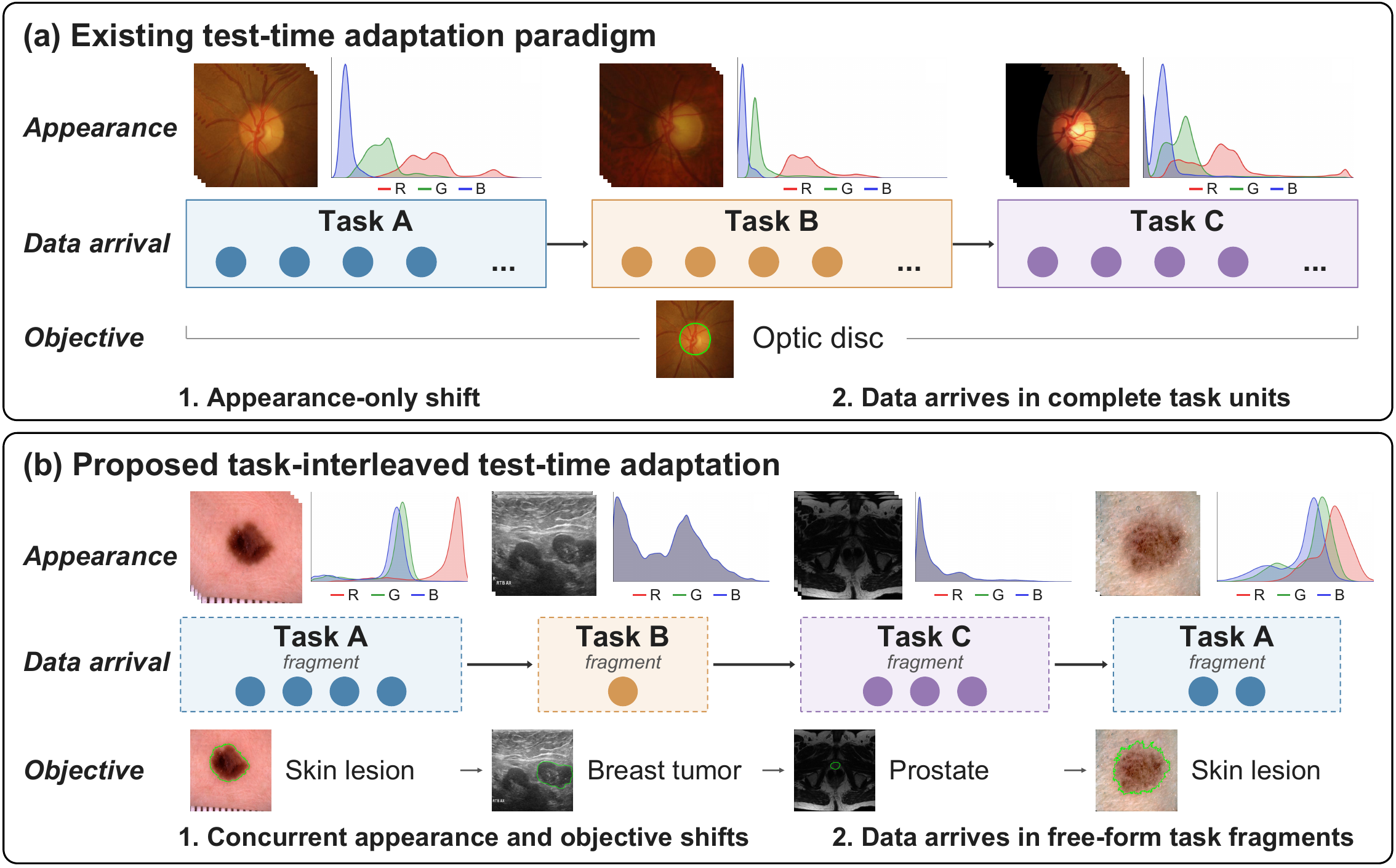}
  \caption{Comparison of the existing test-time adaptation (TTA) paradigm and the proposed task-interleaved test-time adaptation (\titta{}) paradigm. (a) Existing TTA considers only appearance shift across tasks, with data from each task arriving as a complete unit. (b) \titta{} considers concurrent shifts in image appearance and segmentation objective, with data from different tasks arriving as free-form fragments of arbitrary lengths with random arrival order.}
  \label{fig:intro-placeholder}
\end{figure}

The existing TTA paradigm primarily focuses on image appearance variations given a fixed segmentation objective \citep{tent,cotta,dltta,vptta}.
In practice, clinicians may need to analyze images from multiple imaging modalities and delineate different organs or lesions across these modalities to support disease diagnosis or treatment decision-making \citep{zhang2025generalist}.
Thus, universal models may encounter \emph{concurrent shifts in image appearance and segmentation objective across diverse segmentation tasks} \citep{ma2024segment}.
Under such shifts, existing TTA methods may struggle to learn varying image-style characteristics that accompany changes in the segmentation objective, as they mitigate only appearance shifts tied to a fixed objective.
Moreover, current TTA typically considers a simplified scenario where all data from the same task arrive in a complete unit, with sporadic shifts occurring only when tasks switch \citep{cotta,vptta}.
In practice, a universal model may need to process incoming task requests immediately upon arrival to support real-time diagnosis or surgical assistance \citep{saeed2024active}.
In these scenarios, such requests cannot be accumulated, grouped by task, and dispatched to the model.
Thus, data from different tasks may arrive as random fragments without predefined lengths or orders \citep{li2025f}, where \emph{concurrent shifts could occur unexpectedly between these fragments}.
Such unforeseen shifts may disrupt representation learning of existing TTA methods relying on complete task sequences with only mild shifts, hindering stable adaptation to continuously arriving fragments.
Overall, as illustrated in Fig.~\ref{fig:intro-placeholder}(a), current TTA approaches struggle to adapt a universal model to heterogeneous task fragments, where concurrent appearance and objective shifts occur unexpectedly between these fragments.

To this end, as illustrated in Fig.~\ref{fig:intro-placeholder}(b), we investigate a practical paradigm termed \emph{Task-Interleaved Test-Time Adaptation} \emph{(\titta{})}, where test data from heterogeneous segmentation tasks arrive as free-form fragments of arbitrary lengths with random arrival order.
The key challenge of this paradigm is to overcome the unforeseen concurrent shifts in both image appearance and segmentation objective occurring between these fragments.
To mitigate such shifts, our insight involves tackling the complex shifts from two aspects.
First, it is essential to simultaneously exploit the intrinsic appearance- and objective-related representations from incoming fragments to counteract the concurrent appearance and objective shifts.
This idea is motivated by the fact that differences in texture styles (i.e., image appearance) across images account for appearance-oriented shifts \citep{vptta}, while shape variations of segmentation objectives are highly correlated with adaptation performance under objective-oriented shifts \citep{bateson2022shapemoments}.
Second, when shifts occur unexpectedly between task fragments, the adaptation process may struggle to acquire reliable knowledge from incoming fragments in the absence of explicit task boundaries.
Recent advances in image-specific visual prompt tuning \citep{vptta,yin2025capl,hu2026prosfda,zhang2025pass} demonstrate that image-specific representations are essential for capturing variations in image characteristics across tasks \citep{cao2024adaclip}.
Perceiving such variations could enable the model to recognize that the underlying data distribution may shift across tasks, thereby mitigating the disruptions caused by unforeseen shifts.

In this paper, we propose, \emph{to our knowledge, the first} \titta{} framework for medical image segmentation that adapts a universal model to heterogeneous-task data arriving as free-form fragments of arbitrary lengths and arrival orders under concurrent appearance and objective shifts between these fragments.
Our framework, called Image-specific Joint Adaptation (\ours{}), learns appearance- and objective-related representations from incoming images to counteract concurrent shifts in image appearance and segmentation objective, while ensuring that these representations are tailored to each incoming image to alleviate the unforeseen inter-fragment shifts.
Specifically, to simultaneously learn appearance- and objective-related representations, we propose a Joint Perturbation Consistency Training (JPCT) scheme that produces an appearance-aware perturbation by injecting low-frequency noise and an objective-aware perturbation by masking regions strongly associated with the objective, and compels the model to compensate for the perturbed appearance or objective information based on the unperturbed components.
To ensure the appearance- and objective-related representations are tailored to each incoming image, we propose Image-Specific Prior Adapters (ISPA) that extract appearance and structural priors for each image and inject the priors into the model, enabling the model to comprehend the underlying distribution variations across incoming images and to learn image-specific patterns.
The contributions are as follows:
\begingroup
\setlength{\leftmargini}{1.5em}
\begin{itemize}
  \setlength{\itemsep}{0pt}
  \item We study a novel Task-Interleaved Test-Time Adaptation (\titta{}) setting and propose Image-specific Joint Adaptation (\ours{}), which adapts a universal model to free-form fragments from heterogeneous tasks under unforeseen concurrent appearance and objective shifts.
  \item We propose Joint Perturbation Consistency Training (JPCT) to simultaneously extract appearance- and objective-related knowledge from incoming images, thereby mitigating concurrent appearance and objective shifts.
  \item We propose Image-Specific Prior Adapters (ISPA) to ensure the learned appearance- and objective-related representations are tailored to each image, enabling the model to comprehend and overcome the underlying unforeseen inter-fragment shifts.
  \item We conduct extensive experiments on six tasks spanning diverse imaging modalities and segmentation objectives, demonstrating the superiority of our method over state-of-the-art TTA approaches.
\end{itemize}
\endgroup

\section{Related Work}
\label{sec:related_work}

\subsection{Universal Models for Medical Image Segmentation}
\label{subsec:universal_model}

Early deep learning models for medical image segmentation, such as U-Net \citep{unet} and nnU-Net \citep{nnunet}, are predominantly task-specific, with tailored data pipelines and architectures for individual tasks.
More recently, the Segment Anything Model (SAM) \citep{kirillov2023segment}, trained on the large-scale SA-1B dataset, has demonstrated remarkable zero-shot segmentation capability through flexible prompt interactions.
Motivated by this, subsequent studies have explored adapting SAM to medical images.
For example, MedSAM \citep{ma2024segment} fine-tunes SAM on curated medical datasets in a fully supervised manner, and SAM-Med2D \citep{cheng2023sammed2d} further follows this paradigm by scaling training data to 4.6 million medical images.
To mitigate annotation costs, WeakMedSAM \citep{weakmedsam} explores weakly supervised adaptation leveraging image-level labels via sub-class exploration and prompt affinity mining.
Despite these advances, the above methods still require target-domain training data and high-quality pixel-level or image-level annotations, which remains impractical due to data sharing regulations \citep{price2019privacy} and the cost of expert labeling.
Leveraging unlabeled data for efficient universal model adaptation at test time thus remains an open problem.

\subsection{Test-Time Adaptation}
\label{subsec:tta}

Test-Time Adaptation (TTA) \citep{tent} aims to adapt a pre-trained model to unlabeled test data at inference time, addressing distribution shifts between training and test phases.
Existing TTA methods primarily focus on cross-domain scenarios where distribution shifts arise from variations in image appearance caused by different acquisition sites or imaging devices (i.e., domains), while the segmentation objective remains unchanged.
Single-domain TTA methods adapt a model to a single target domain under a static distribution shift \citep{tent,grata,wu2025sam,tarvainen2017mean,dltta}.
For example, Tent \citep{tent} applies entropy minimization on model predictions and updates only batch normalization layers to reduce computational overhead.
GraTa \citep{grata} aligns the pseudo-gradient with an auxiliary entropy-derived gradient and employs a cosine-similarity-based dynamic learning rate to stabilize optimization.
SAM-TTA \citep{wu2025sam} further explores adapting SAM to individual target tasks by employing a self-adaptive Bezier curve-based transformation to recalibrate input styles.
Nevertheless, error accumulation inevitably arises when applying single-domain TTA to scenarios where multiple target domains arrive sequentially, as they neglect distribution shifts across successive domains.

To address this, Continual Test-Time Adaptation (CTTA) has been proposed to facilitate model adaptation across multiple sequentially arriving target domains \citep{cotta,sar,vptta,xu2026moie}.
For example, CoTTA \citep{cotta} employs augmentation-averaged pseudo labels with stochastic parameter restoration to prevent catastrophic forgetting.
SAR \citep{sar} enhances adaptation stability by filtering high-entropy samples and applying sharpness-aware entropy minimization.
VPTTA \citep{vptta} introduces image-specific visual prompts with a feature alignment loss to mitigate domain style discrepancies between successive domains.
MoIE \citep{xu2026moie} further considers the scenario where incomplete data from different domains may arrive in random order, introducing a Mixture of Incremental Experts to dynamically allocate lightweight experts to incoming data streams.

Despite this progress, existing TTA methods do not explicitly address \emph{concurrent} shifts in both image appearance and segmentation objective.
Although MoIE considers domain fragments that arrive in random order, it handles only appearance shifts under a fixed segmentation objective.
Moreover, data from different tasks may arrive as random fragments, making such unforeseen concurrent shifts between adjacent fragments difficult to mitigate.

\section{Method}
\label{sec:method}

\begin{figure*}[!htb]
  \centering
  \includegraphics[width=\textwidth]{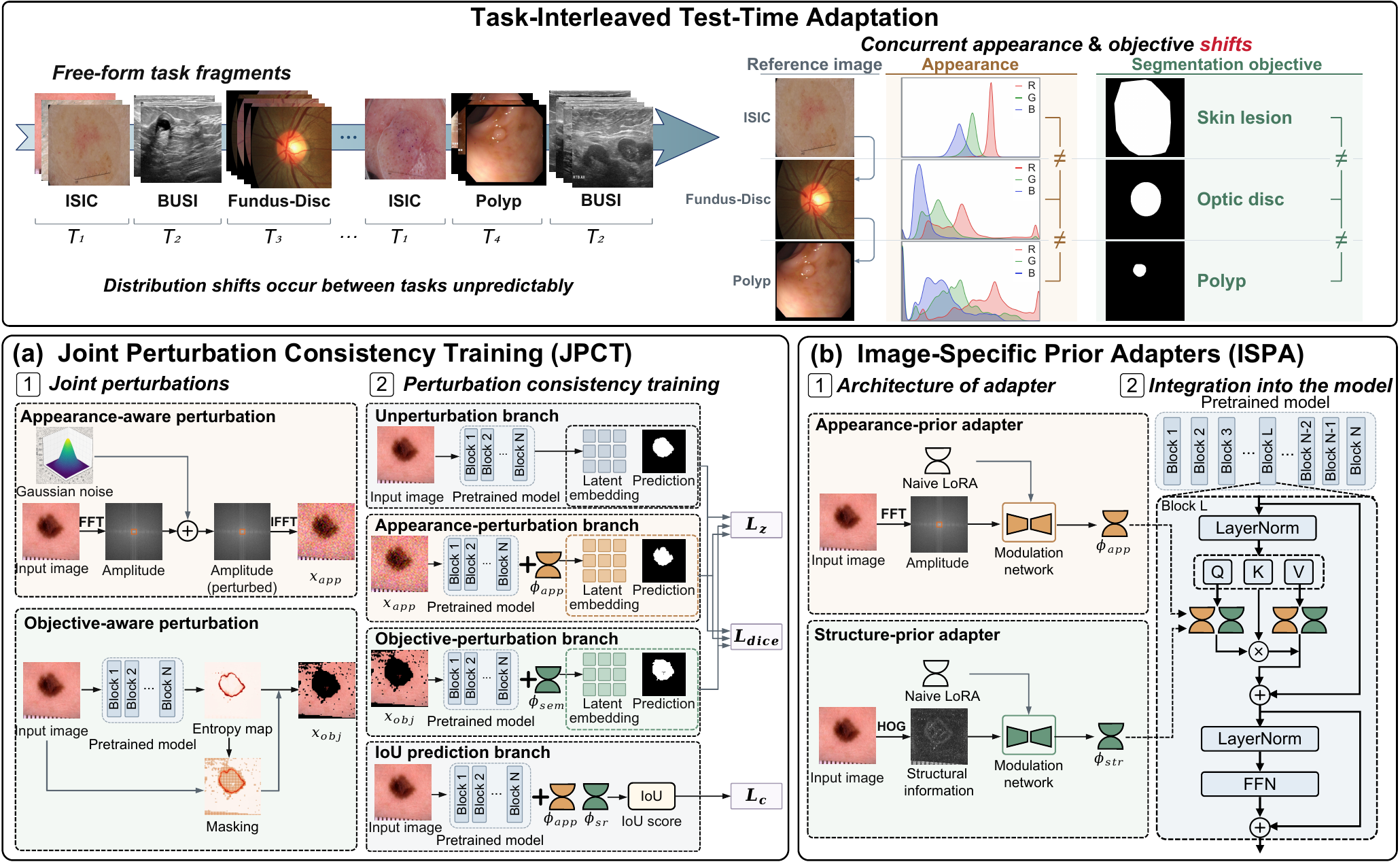}
  \caption{Overview of Task-Interleaved Test-Time Adaptation (\titta{}) and Image-specific Joint Adaptation (\ours{}). In \titta{}, shifts in appearance and segmentation objective arise unexpectedly across fragments. To overcome such shifts, \ours{} learns appearance- and objective-related representations tailored to each image. Specifically, (a) to mitigate concurrent appearance and objective shifts, we design Joint Perturbation Consistency Training (JPCT, Sec.~\ref{subsec:jpct}), acquiring appearance- and objective-related representations via appearance- and objective-aware perturbation consistency. (b) To ensure these representations are tailored to each incoming image, we introduce Image-Specific Prior Adapters (ISPA, Sec.~\ref{subsec:ispa}), which inject appearance-prior and structure-prior adapters into the model and are updated during JPCT, enabling the model to comprehend the distribution variations across incoming images.}
  \label{fig:framework}
\end{figure*}

In the task-interleaved test-time adaptation setting (\titta{}), a pre-trained model is adapted online to unlabeled test data from diverse segmentation tasks, which arrive as fragments of arbitrary length and order under simultaneous shifts in image appearance and segmentation objective.
Formally, test data from $N$ target tasks is organized into fragments $\{R_{ij}\}_{i\in\{1,\ldots,N\},\,j\in\{1,\ldots,M_{i}\}}$, where $R_{ij}$ denotes the $j$-th fragment of task $\mathcal{T}_{i}$ and $M_{i}$ is the fragment count for that task.
The fragments are delivered in random order with random lengths $N^{\mathrm{f}}_{ij}$, subject to $\sum_{i=1}^{N}\sum_{j=1}^{M_{i}}N^{\mathrm{f}}_{ij}=N_{\mathrm{test}}$, where $N_{\mathrm{test}}$ is the total number of test images.
Our goal is to adapt the model to these free-form fragments under unforeseen shifts in both image appearance and segmentation objective.

Adapting a universal model in the \titta{} setting poses two challenges for existing TTA methods.
First, current methods primarily address appearance shifts under a fixed segmentation objective \citep{vptta,cotta,xu2026moie}. As a result, they may overfit to a specific objective and struggle to adapt to tasks with different segmentation objectives.
Second, existing methods assume that shifts occur between complete task sequences \citep{cotta}. 
However, in \titta{}, shifts arise unexpectedly between task fragments of arbitrary length, potentially disrupting the representation learning of methods that rely on stable inter-task transitions.

To overcome such shifts in \titta{}, we propose Image-specific Joint Adaptation (\ours{}).
As illustrated in Fig.~\ref{fig:framework}, \ours{} learns image-specific appearance- and objective-related representations from incoming images to counteract such shifts.
To mitigate shifts in both image appearance and segmentation objective, we propose Joint Perturbation Consistency Training (JPCT, Sec.~\ref{subsec:jpct}), which acquires appearance- and objec\-tive-related representations from each incoming image via appear\-ance- and objec\-tive-aware perturbation consistency training.
To ensure these representations are tailored to each incoming image, we further introduce Image-Specific Prior Adapters (ISPA, Sec.~\ref{subsec:ispa}), which extract appearance and structural priors from each image and inject them into the model.
These priors enable the model to comprehend underlying distribution shifts across task fragments, mitigating such unforeseen shifts.

\subsection{Joint Perturbation Consistency Training}
\label{subsec:jpct}

Existing TTA methods primarily rely on entropy minimization \citep{tent} or pseudo-labeling \citep{tarvainen2017mean,cotta} as adaptation objectives for learning representations from incoming images.
However, these methods do not explicitly guide the model to acquire appearance- and objective-related knowledge when adapting to each incoming image, thereby failing to mitigate concurrent shifts in both image appearance and segmentation objective.
To extract effective knowledge from images without ground truth, visual perturbation learning provides an effective self-supervised paradigm by compensating knowledge contained in the perturbed content based on contextual information from the unperturbed content \citep{he2022masked,zhang2025dc2t,hoyer2023mic}.
Inspired by this, we propose a Joint Perturbation Consistency Training (JPCT) method, which simultaneously acquires appearance- and objective-related representations from each incoming image via appearance- and objective-aware perturbation consistency training.

\subsubsection{Joint Perturbations}
\label{subsubsec:joint-perturb}

\begin{figure*}[!htb]
  \centering
  \includegraphics[width=\textwidth]{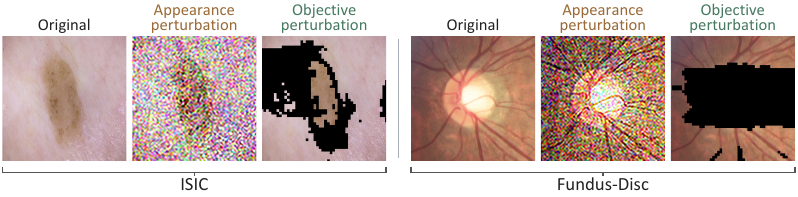}
  \caption{Examples of the appearance and objective perturbations on two images from the ISIC and Fundus-Disc tasks.}
  \label{fig:perturbation-examples}
\end{figure*}

\textbf{Appearance-aware perturbation.}
\label{subsubsec:appearance-perturb}
The low-frequency components of the amplitude spectrum are associated with appearance characteristics \citep{vptta}.
Injecting random noise into these components disrupts the image appearance.
Since the phase spectrum of the image remains unmodified, the objective-related information remains intact under this perturbation, as shown in Fig.~\ref{fig:perturbation-examples}.
Let $x \in \mathbb{R}^{3 \times H \times W}$ denote an input image, where $H$ and $W$ are the image height and width, respectively.
We apply the Fast Fourier Transform \citep{cooley1965fft} $\mathcal{F}$ to $x$ and obtain the amplitude spectrum $\mathcal{F}^{\mathcal{A}}(x)$ and the phase spectrum $\mathcal{F}^{\mathcal{P}}(x)$.
The low-frequency component is extracted as $\mathcal{F}^{\mathcal{A}}_L(x) = \mathcal{F}^{\mathcal{A}}(x) \odot \Omega_\rho$, where $\odot$ denotes the element-wise product.
Here, $\Omega_\rho=\mathbf{1}_{(h,w)\in[-\rho H:\rho H,\,-\rho W:\rho W]}$ is a binary mask that controls the scale of the low-frequency region at level $\rho$.
Entries of $\Omega_\rho$ equal 1 within the central region and 0 elsewhere.
We then inject Gaussian noise $\epsilon\sim\mathcal{N}(\mathbf{0},\mathbf{I})$ into the low-frequency component,
\begin{equation}
  \tilde{\mathcal{F}}^{\mathcal{A}}_L(x) = \mathcal{F}^{\mathcal{A}}_L(x) + \sigma\epsilon,
  \label{eq:fft-noise}
\end{equation}
where $\sigma$ denotes the standard deviation of the noise.
The appearance-perturbed image is then reconstructed via the inverse Fast Fourier Transform $\mathcal{F}^{-1}$,
\begin{equation}
  \tilde{x}_{\mathrm{app}}=\mathcal{F}^{-1}\!\big(\tilde{\mathcal{F}}^{\mathcal{A}}(x),\,\mathcal{F}^{\mathcal{P}}(x)\big),
  \label{eq:appearance-view}
\end{equation}
where $\tilde{\mathcal{F}}^{\mathcal{A}}(x)$ is formed by replacing the low-frequency component of $\mathcal{F}^{\mathcal{A}}(x)$ with the perturbed $\tilde{\mathcal{F}}^{\mathcal{A}}_L(x)$.

\textbf{Objective-aware perturbation.}
\label{subsubsec:objective-perturb}
The model typically exhibits high prediction uncertainty in regions corresponding to the segmentation objective and its boundary.
We mask these high-uncertainty regions to produce a visual input with disrupted objective-related information (Fig.~\ref{fig:perturbation-examples}).
We input the image $x$ into the pre-trained source model $f$ and obtain the segmentation probability map $\hat{\pi}$.
The pixel-level uncertainty $u_{hw}$ is computed from $\hat{\pi}$ as
\begin{equation}
  u_{hw} = -\hat{\pi}_{hw}\log\hat{\pi}_{hw} - (1{-}\hat{\pi}_{hw})\log(1{-}\hat{\pi}_{hw}),
  \label{eq:entropy}
\end{equation}
where $h \in \{1,\ldots,H\}$ and $w \in \{1,\ldots,W\}$.
We partition the image into $N_{\mathrm{tok}}$ non-overlapping image tokens.
We then derive the token-level uncertainty $\bar{u}_k$ for the $k$-th token by averaging $u_{hw}$ over its spatial region $\mathcal{P}_k$,
\begin{equation}
  \bar{u}_k = \frac{1}{|\mathcal{P}_k|} \sum_{(h,w) \in \mathcal{P}_k} u_{hw}, \quad k \in \{1,\ldots,N_{\mathrm{tok}}\},
  \label{eq:token-uncertainty}
\end{equation}
where $|\mathcal{P}_k|$ denotes the number of pixels within the $k$-th token region.
The tokens with the highest $\kappa\%$ uncertainty scores are selected and blackened,
\begin{equation}
  \tilde{x}_{\mathrm{obj}} = \Omega_\kappa(x),
  \label{eq:objective-view}
\end{equation}
where $\Omega_\kappa = \mathbf{1}_{k \in \mathcal{S}_\kappa}$ is a token-level binary mask and $\mathcal{S}_\kappa$ denotes the set of selected tokens.
Entries equal to 1 indicate that the corresponding image regions are blackened.

\subsubsection{Perturbation Consistency Training}
\label{subsubsec:consistency}

After deriving the appearance- and objective-perturbed inputs, we adapt the source model to incoming images by requiring it to produce predictions consistent with those from the unperturbed input.
This requires the model to simultaneously comprehend the appearance characteristics and the objective-related information of the input.
We employ a teacher-student framework to ensure stable adaptation, where the parameters of the teacher $f^T$ are updated as the Exponential Moving Average (EMA) \citep{tarvainen2017mean} of the parameters of the student $f^S$.
Specifically, each perturbed input $\tilde{x}_{b}$, $b \in \{\mathrm{app},\,\mathrm{obj}\}$, is fed into the student to derive the latent embedding $z^S_b$ from the image encoder of the source model and the predicted segmentation mask $Y^S_b$.
The unperturbed image $x$ is fed into the teacher to derive the reference embedding $z^T$ and the reference mask $Y^T$.

We enforce consistency between the perturbed branches and the teacher at both the embedding level and the output level.
For embedding level consistency, we employ a cosine similarity loss for each branch $b$,
\begin{equation}
  \mathcal{L}_{z,b} = 1 - \frac{\langle z^S_b,\, z^T \rangle}{\|z^S_b\| \cdot \|z^T\|},
  \label{eq:cosine}
\end{equation}
where $\langle \cdot,\, \cdot \rangle$ denotes the dot product and $\|\cdot\|$ denotes the Euclidean norm.
For output level consistency, we employ the Dice loss $\mathcal{L}_{\mathrm{Dice},b}$ \citep{dice} to measure the overlap between $Y^S_b$ and $Y^T$.
To mitigate prediction uncertainty in the absence of ground truth, we further adopt an IoU confidence maximization loss \citep{wu2025sam},
\begin{equation}
  \mathcal{L}_{c} = 1 - \hat{s}, \quad \hat{s} = f^S(x,\, p),
  \label{eq:conf}
\end{equation}
where $p$ denotes a visual prompt (e.g., a bounding box), and $\hat{s}$ is the predicted IoU score obtained by feeding the unperturbed image $x$ and prompt $p$ into the student model.
The overall JPCT objective combines these terms as
\begin{equation}
  \mathcal{L} = \mathcal{L}_{c} + \sum_{b \in \{\mathrm{app},\,\mathrm{obj}\}}\!\big(\lambda_{z}\,\mathcal{L}_{z,b} + \lambda_{\mathrm{Dice}}\,\mathcal{L}_{\mathrm{Dice},b}\big),
  \label{eq:jpct}
\end{equation}
where $\lambda_{z}$ and $\lambda_{\mathrm{Dice}}$ denote balancing weights for the embedding level and output level consistency losses, respectively.

\subsection{Image-Specific Prior Adapters}
\label{subsec:ispa}

Since appearance and objective shifts occur unexpectedly across task fragments, perturbation consistency training may struggle to acquire effective representations from incoming fragments \citep{kong2023understanding}.
Incorporating image-specific priors into the learning process enables the model to perceive image representation variations when shifts occur, discerning discrepancies between adjacent fragments and capturing representative features from each fragment \citep{cao2024adaclip}.
We thus propose Image-Specific Prior Adapters (ISPA), which embed image-specific appearance and structural priors into the model to acquire knowledge from each task fragment under unforeseen shifts.

\subsubsection{Architecture of Adapter}
\label{subsubsec:adapter}

ISPA is built upon Low-Rank Adapters (LoRA) \citep{lora}, which decompose weight updates into two low-rank matrices for parameter-efficient adaptation.
Let $W_0 \in \mathbb{R}^{d \times d}$ denote frozen pre-trained weights, where $d$ is the feature dimension.
The LoRA forward pass is formulated as
\begin{equation}
  h' = W_0 h + B A h,
  \label{eq:lora}
\end{equation}
where $h$ and $h'$ denote input and output features, respectively, and $A \in \mathbb{R}^{r \times d}$ and $B \in \mathbb{R}^{d \times r}$ are low-rank adapter matrices with rank $r \ll d$.
We detail the ISPA architecture below.

\textbf{Appearance-prior adapter.}
Within ISPA, we randomly initialize a dedicated low-rank adapter $(A_{\mathrm{app}},\, B_{\mathrm{app}})$ for the appearance perturbation.
For the input image $x$, we extract its low-frequency amplitude component $\mathcal{F}^{\mathcal{A}}_L(x)$ as described in Sec.~\ref{subsubsec:appearance-perturb}.
An appearance-prior modulation network $\psi_{\mathrm{app}}$ transforms this component into modulation coefficients $(\gamma_{\mathrm{app}},\,\beta_{\mathrm{app}}) = \psi_{\mathrm{app}}(\mathcal{F}^{\mathcal{A}}_L(x))$.
The modulation network is implemented as a single 2D convolutional layer.
These coefficients modulate the projection matrix $A_{\mathrm{app}}$ via
\begin{equation}
  \tilde{A}_{\mathrm{app}} = (1 + \gamma_{\mathrm{app}}) \cdot A_{\mathrm{app}} + \beta_{\mathrm{app}}.
  \label{eq:film}
\end{equation}
Intuitively, the low-frequency amplitude reflects the appearance characteristics of the image, such as illumination, contrast, and color distribution.
Injecting such an appearance-related prior into the model could enable it to produce predictions on the appearance-perturbed input consistent with those on the unperturbed input.

\textbf{Structure-prior adapter.}
For the objective-aware perturbation, we similarly initialize a dedicated low-rank adapter $(A_{\mathrm{str}},\, B_{\mathrm{str}})$ at random.
We employ the Histogram of Oriented Gradients (HOG) \citep{hog} to extract structural prior features from the input image $x$.
Specifically, a two-channel convolution generates gradients along the horizontal and vertical axes.
Histogram statistics are then computed from the resulting gradients using 9 orientation bins per color channel (3 channels) within non-overlapping $8 \times 8$ pixel cells.
This yields a feature map $F_{\mathrm{HOG}} \in \mathbb{R}^{27 \times \frac{H}{8} \times \frac{W}{8}}$.
A structure-prior modulation network $\psi_{\mathrm{str}}$ transforms this feature map into modulation coefficients $(\gamma_{\mathrm{str}},\,\beta_{\mathrm{str}}) = \psi_{\mathrm{str}}(F_{\mathrm{HOG}})$.
The modulation network is also implemented as a single 2D convolutional layer.
These coefficients modulate the projection matrix $A_{\mathrm{str}}$ following Eq.~\eqref{eq:film} to derive $\tilde{A}_{\mathrm{str}}$.
By computing image gradients, the HOG descriptor captures local edge directions.
This local structural information enables the model to align predictions on the objective-perturbed input with those on the unperturbed input.

\subsubsection{Integration into the Model}
\label{subsubsec:integration}

We embed the ISPA into the query and value of the self-attention layer of each block of the source model, which consists of $L$ blocks indexed by $\ell \in \{1,\ldots,L\}$.
For the appearance-prior adapter, $\tilde{A}^q_{\mathrm{app}} = \{\tilde{A}^{q,1}_{\mathrm{app}},\ldots,\tilde{A}^{q,L}_{\mathrm{app}}\}$ denotes the collection of appearance-adapter matrices applied to the query projection across all $L$ blocks, and $\tilde{A}^v_{\mathrm{app}} = \{\tilde{A}^{v,1}_{\mathrm{app}},\ldots,\tilde{A}^{v,L}_{\mathrm{app}}\}$ denotes those applied to the value projection.
The structure-prior adapter parameters $\tilde{A}^q_{\mathrm{str}}$ and $\tilde{A}^v_{\mathrm{str}}$ are defined analogously.
The matrices $B_{\mathrm{app}}$ and $B_{\mathrm{str}}$ also contain a dedicated parameter subset for each of $L$ blocks.
When the appearance-prior adapter is embedded into the $\ell$-th block, the query $q^\ell$ and the value $v^\ell$ are computed as
\begin{equation}
  \begin{aligned}
    q^\ell &= W_0^{q,\ell}\, h^\ell + B_{\mathrm{app}}^{q,\ell} \tilde{A}_{\mathrm{app}}^{q,\ell}\, h^\ell, \\
    v^\ell &= W_0^{v,\ell}\, h^\ell + B_{\mathrm{app}}^{v,\ell} \tilde{A}_{\mathrm{app}}^{v,\ell}\, h^\ell,
  \end{aligned}
  \label{eq:lora-inject}
\end{equation}
where $h^\ell$ denotes the input to the self-attention layer of the $\ell$-th block, and $W_0^{q,\ell}$ and $W_0^{v,\ell}$ are the frozen query and value projections, respectively.
When both the appearance-prior and structure-prior adapters are embedded into the $\ell$-th block, the forward pass becomes
\begin{equation}
  \begin{aligned}
    q^\ell &= W_0^{q,\ell}\, h^\ell + (B_{\mathrm{app}}^{q,\ell} \tilde{A}_{\mathrm{app}}^{q,\ell} + B_{\mathrm{str}}^{q,\ell} \tilde{A}_{\mathrm{str}}^{q,\ell})\, h^\ell, \\
    v^\ell &= W_0^{v,\ell}\, h^\ell + (B_{\mathrm{app}}^{v,\ell} \tilde{A}_{\mathrm{app}}^{v,\ell} + B_{\mathrm{str}}^{v,\ell} \tilde{A}_{\mathrm{str}}^{v,\ell})\, h^\ell.
  \end{aligned}
  \label{eq:route}
\end{equation}

\subsection{Overall Adaptation Process}
\label{subsec:overall}

Given an image $x$, we construct the appearance-perturbed image $\tilde{x}_{\mathrm{app}}$ and the objective-perturbed image $\tilde{x}_{\mathrm{obj}}$.
We denote the parameters of an adapter as $\phi = (\tilde{A},\, B)$ and let $f_\phi$ represent the model with that adapter embedded.
The complete ISPA parameter sets of the student and teacher models are defined as $\Phi^S\!=\!\{\phi^S_{\mathrm{app}},\, \phi^S_{\mathrm{str}}\}$ and $\Phi^T\!=\!\{\phi^T_{\mathrm{app}},\, \phi^T_{\mathrm{str}}\}$, respectively.
Each perturbed image is forwarded through the student model with its corresponding adapter, yielding
$(Y^S_{\mathrm{app}},\, z^S_{\mathrm{app}})\!=\!f_{\phi^S_{\mathrm{app}}}(\tilde{x}_{\mathrm{app}},\, p)$
and
$(Y^S_{\mathrm{obj}},\, z^S_{\mathrm{obj}})\!=\!f_{\phi^S_{\mathrm{str}}}(\tilde{x}_{\mathrm{obj}},\, p)$.
Concurrently, the unperturbed image $x$ is forwarded through the teacher model $f_{\Phi^T}$, producing the reference embedding $z^T$ and the reference mask $Y^T$.
Additionally, $x$ is forwarded through the student model $f_{\Phi^S}$ with both adapters active to derive the IoU prediction $\hat{s}$ for the confidence maximization loss $\mathcal{L}_c$.
The adapters embedded into the student model are optimized by minimizing the overall objective in Eq.~\eqref{eq:jpct}.
The adapters embedded into the teacher model are then updated via EMA: $\Phi^T_{n} = \alpha\,\Phi^T_{n-1} + (1-\alpha)\,\Phi^S_{n}$, where $n$ denotes the current adaptation step and $\alpha$ is the momentum coefficient.
Finally, the segmentation prediction for $x$ is derived by forwarding it through the updated student model with both adapters active.
Algorithm~\ref{alg:ija} presents the pseudocode of the proposed \ours{} method.

\begin{algorithm}[!htb]
  \caption{\ours{} method.}
  \label{alg:ija}
  \small
  \begin{algorithmic}[1]
    \Require The frozen pre-trained model $f$; ISPA parameters for the student model $\Phi^S_{n-1}$ and teacher model $\Phi^T_{n-1}$; appearance-prior and structure-prior modulation networks $\psi_{\mathrm{app}}$ and $\psi_{\mathrm{str}}$.
    \Input Input image $x$; visual prompt $p$ (e.g., a bounding box); current adaptation step $n$.
    \Output Adapted prediction $Y$.

    \State $\triangleright$ \textbf{Generate perturbed inputs:}
    \State $\tilde{x}_{\mathrm{app}} \gets \mathcal{F}^{-1}\!\big(\tilde{\mathcal{F}}^{\mathcal{A}}(x),\,\mathcal{F}^{\mathcal{P}}(x)\big)$ \hfill (Eq.~\eqref{eq:appearance-view})
    \State $\tilde{x}_{\mathrm{obj}} \gets \Omega_\kappa(x)$ \hfill (Eq.~\eqref{eq:objective-view})

    \State $\triangleright$ \textbf{Obtain the ISPA:}
    \State $\tilde{A}_{\mathrm{app}} \gets (1 + \gamma_{\mathrm{app}}) \cdot A_{\mathrm{app}} + \beta_{\mathrm{app}}$, where $(\gamma_{\mathrm{app}},\beta_{\mathrm{app}}) = \psi_{\mathrm{app}}(\mathcal{F}^{\mathcal{A}}_L(x))$ \hfill (Eq.~\eqref{eq:film})
    \State $\tilde{A}_{\mathrm{str}} \gets (1 + \gamma_{\mathrm{str}}) \cdot A_{\mathrm{str}} + \beta_{\mathrm{str}}$, where $(\gamma_{\mathrm{str}},\beta_{\mathrm{str}}) = \psi_{\mathrm{str}}(F_{\mathrm{HOG}}(x))$ \hfill (Eq.~\eqref{eq:film})
    \State $\phi^S_{\mathrm{app}} \gets (\tilde{A}_{\mathrm{app}},\, B_{\mathrm{app}})$, \quad $\phi^S_{\mathrm{str}} \gets (\tilde{A}_{\mathrm{str}},\, B_{\mathrm{str}})$

    \State $\triangleright$ \textbf{Update the ISPA through JPCT:}
    \State $Y^S_{\mathrm{app}},\, z^S_{\mathrm{app}} \gets f_{\phi^S_{\mathrm{app}}}(\tilde{x}_{\mathrm{app}},\, p)$
    \State $Y^S_{\mathrm{obj}},\, z^S_{\mathrm{obj}} \gets f_{\phi^S_{\mathrm{str}}}(\tilde{x}_{\mathrm{obj}},\, p)$
    \State $Y^T,\, z^T \gets f_{\Phi^T_{n-1}}(x,\, p)$, \quad where $\Phi^T_{n-1} = \{\phi^T_{\mathrm{app}},\, \phi^T_{\mathrm{str}}\}_{n-1}$
    \State $\hat{s} \gets f_{\Phi^S_{n-1}}(x,\, p)$
    \State Backward and update $\Phi^S_{n-1} \to \Phi^S_{n}$ by Eq.~\eqref{eq:jpct}

    \State $\Phi^T_{n} \gets \alpha\,\Phi^T_{n-1} + (1-\alpha)\,\Phi^S_{n}$

    \State $\triangleright$ \textbf{Final prediction:}
    \State $Y \gets f_{\Phi^S_{n}}(x,\, p)$
    \State \Return $Y$
  \end{algorithmic}
\end{algorithm}

\section{Experiments}
\label{sec:experiments}

\subsection{Datasets and Experiment Settings}

\subsubsection{Datasets}

We collect five publicly available medical image segmentation datasets that span diverse imaging modalities and anatomical structures, and organize them into six segmentation tasks by modality and segmentation objective. Specifically,
\textbf{ISIC} \citep{isic2017} is from the ISIC 2017 challenge, a dermoscopic dataset for skin lesion segmentation comprising 2{,}750 images.
\textbf{BUSI} \citep{busi} consists of 647 breast ultrasound images for tumor segmentation.
\textbf{Fundus-Disc} and \textbf{Fundus-Cup} constitute two separate segmentation tasks derived from the REFUGE dataset \citep{refuge}, which provides 1{,}200 color fundus photographs. The two tasks target optic disc and optic cup segmentation, respectively.
\textbf{Polyp} comprises 1{,}992 colonoscopy images for colorectal polyp segmentation, collected from the Kvasir-SEG, CVC-ClinicDB, and CVC-ColonDB datasets \citep{polyp}.
\textbf{Prostate} is derived from the PROMISE12 dataset \citep{promise12}, which consists of 37 transverse T2-weighted MR volumes for prostate gland segmentation. We extract the 2D axial slices containing the prostate gland from these volumes, yielding 594 slices.
Each dataset is preprocessed via its respective pipeline, which includes center-cropping, intensity normalization, and resizing to $1024 \times 1024$.

\subsubsection{Experimental Setting and Evaluation Metrics}
\label{subsubsec:setting}

\begin{figure}[!htbp]
  \centering
  \includegraphics[width=0.8\columnwidth]{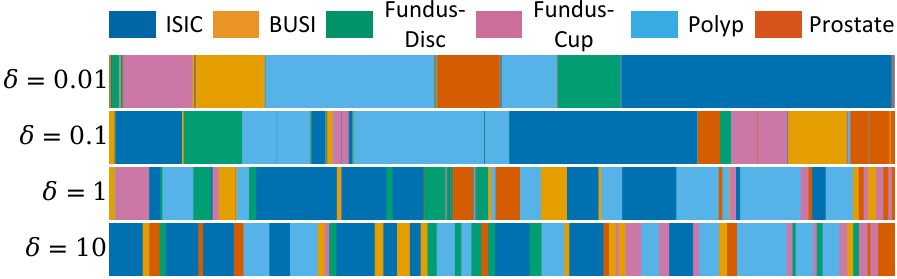}
  \caption{Illustration of data streams produced with varying $\delta$. Fragments from distinct segmentation tasks are randomly interleaved, simulating unforeseen task transitions.}
  \label{fig:datastream}
\end{figure}

In the \titta{} setting, the model first updates its parameters on incoming unlabeled test images and then immediately produces predictions for them.
To simulate this setting, we partition each task $i$ into $M_i=10$ fragments, where $M_i$ denotes the number of fragments from the $i$-th task.
The fragment-length vector $\mathbf{N}^{\mathrm{f}}_i = (N^{\mathrm{f}}_{i1}, \dots, N^{\mathrm{f}}_{iM_i})$ is sampled from a Dirichlet distribution with parameter $\delta$, where $N^{\mathrm{f}}_{ij}$ denotes the length of the $j$-th fragment from the $i$-th task, subject to $N^{\mathrm{f}}_{ij} \ge 0$ and $\sum_{j=1}^{M_i} N^{\mathrm{f}}_{ij} = N_i$, and $N_i$ is the number of test images in task $i$.
The parameter $\delta$ controls the inter-fragment instability of the data stream, where a larger $\delta$ induces more frequent task transitions, as illustrated in Fig.~\ref{fig:datastream}.
Fragments from all tasks are subsequently interleaved at random to form a test stream with unforeseen task transitions.
In our experiments, we set $\delta=1$.
We randomly generate five such test streams and conduct all subsequent experiments on them.
During adaptation, we perform a single parameter update for each sample.
Following prior work~\citep{ma2024segment}, we employ the oracle bounding box derived from the ground-truth mask as the input visual prompt.
We evaluate segmentation performance using the Dice Similarity Coefficient (DSC) and the 95th percentile Hausdorff Distance (HD).

\subsection{Implementation Details}
\label{subsec:impl}

We adopted SAM ViT-B \citep{kirillov2023segment} as the segmentation backbone.
During adaptation, the backbone parameters remained frozen while only the proposed Image-Specific Prior Adapters (ISPA) were updated.
The rank of each low-rank branch in ISPA was set to $r=4$, where matrix $A$ was initialized with Kaiming uniform and $B$ was initialized to zero.
Each modulation network $\psi$ was implemented as a single 2D convolutional layer with zero initialization.
The modulation networks were updated jointly with the ISPA parameters during adaptation.
We employed the Adam optimizer with a learning rate of $1 \times 10^{-3}$ and a batch size of 1.
Hyperparameters were set empirically as follows: for the appearance-aware perturbation, the low-frequency ratio $\rho=0.1$ and noise standard deviation $\sigma=3$; for the objective-aware perturbation, the masking ratio $\kappa=30\%$; the loss weights $\lambda_{z}=10$ and $\lambda_{\mathrm{Dice}}=1$; and the EMA momentum coefficient $\alpha=0.999$.
All experiments were conducted on a single NVIDIA GeForce RTX 4090 GPU.

\subsection{Comparison with Existing Methods}

\subsubsection{Compared Methods}
\label{subsubsec:compared}

We evaluate \ours{} against a baseline and eight representative test-time adaptation methods.
All TTA methods are continuously adapted across the entire test stream without resetting, using the default hyperparameters from the original implementation of each method.
\textbf{SourceOnly}, the baseline, applies the pre-trained segmentation backbone directly to target tasks without adaptation.
For single-domain TTA methods, we compare with \textbf{Tent} \citep{tent}, which adapts the LayerNorm parameters by minimizing prediction entropy;
\textbf{GraTa} \citep{grata}, which aligns the pseudo-gradient with an auxiliary entropy-derived gradient and employs a cosine-similarity-based dynamic learning rate to stabilize optimization;
\textbf{Mean Teacher (MT)} \citep{tarvainen2017mean}, which adapts through a teacher-student framework where the teacher parameters are an exponential moving average of the student;
and \textbf{SAM-TTA} \citep{wu2025sam}, which employs a self-adaptive Bezier curve-based transformation to recalibrate input styles toward the SAM pre-training distribution.
For continual test-time domain adaptation methods, we compare with \textbf{CoTTA} \citep{cotta}, which enhances supervision via test-time augmentation and stochastic parameter restoration;
\textbf{SAR} \citep{sar}, which strengthens adaptation stability through entropy-based sample selection that filters out unreliable predictions;
\textbf{VPTTA} \citep{vptta}, which mitigates domain style discrepancies by learning visual prompts and aligning normalization statistics.
Additionally, we compare with \textbf{MoIE} \citep{xu2026moie}, which considers data arriving in random fragments where only image appearance shift occurs across fragments.
It introduces a Mixture of Incremental Experts to dynamically allocate lightweight experts to incoming domain fragments, yet does not account for simultaneous shifts in both image appearance and segmentation objective.

\subsubsection{Experimental Results}
\begin{table*}[!htb]
  \centering
  \caption{Quantitative comparison of the test-time adaptation methods across six medical image segmentation tasks, measured by the Dice Similarity Coefficient (DSC) and the 95th percentile Hausdorff Distance (HD) over five test streams. Values are reported as the mean and standard deviation across five streams. Overall indicates the mean performance across all tasks. The best and second-best results are highlighted in \textbf{bold} and \underline{underlined}, respectively. $^{*}$ denotes $p$-value $<0.05$ when compared with the second-best method based on a paired $t$-test.}
  \label{tab:main-results}
  \renewcommand{\cellset}{%
    \renewcommand{\arraystretch}{0.67}%
    \setlength{\extrarowheight}{0pt}%
    \nomakegapedcells
  }
  \newcommand{\mainresultpanel}[1]{%
    \begingroup
    \footnotesize
    \begin{tabular*}{\linewidth}{@{\extracolsep{\fill}}l*{7}{c}@{}}#1\end{tabular*}%
    \endgroup
  }
  \begin{minipage}[t]{\textwidth}
    \vspace{0pt}
    \centering
    {\footnotesize (a) DSC (\%) $\uparrow$\par}\smallskip
    \setlength{\tabcolsep}{1pt}
    \renewcommand{\arraystretch}{0.67}
    \mainresultpanel{%
        \hline \hline
        \multirow{2}{*}{Method} & \multirow{2}{*}{ISIC~\citep{isic2017}} & \multirow{2}{*}{BUSI~\citep{busi}} & \multicolumn{2}{c}{Fundus~\citep{refuge}} & \multirow{2}{*}{Polyp~\citep{polyp}} & \multirow{2}{*}{Prostate~\citep{promise12}} & \multirow{2}{*}{Overall} \\
        \cline{4-5}
        &  &  & Disc & Cup &  &  &  \\
        \hline
        SourceOnly
        & 73.91$\pm$0.00 & 78.05$\pm$0.00 & 57.07$\pm$0.00 & 62.75$\pm$0.00 & 83.51$\pm$0.00 & 86.84$\pm$0.00 & 73.69$\pm$0.00 \\
        \hline
        Tent~\citep{tent}
        & 75.64$\pm$0.13 & 78.75$\pm$0.24 & 58.64$\pm$0.63 & 62.91$\pm$0.06 & 84.82$\pm$0.16 & 86.20$\pm$0.40 & 74.49$\pm$0.20 \\
        GraTa~\citep{grata}
        & 73.36$\pm$0.14 & 76.88$\pm$0.29 & 56.06$\pm$0.50 & 62.53$\pm$0.29 & 84.10$\pm$0.05 & 84.95$\pm$1.27 & 72.98$\pm$0.26 \\
        MT~\citep{tarvainen2017mean}
        & 81.07$\pm$0.47 & 80.80$\pm$0.52 & 65.92$\pm$1.46 & 65.53$\pm$0.61 & \underline{87.64$\pm$0.44} & \underline{88.25$\pm$0.49} & 78.20$\pm$0.29 \\
        SAM-TTA~\citep{wu2025sam}
        & 80.81$\pm$0.61 & 80.05$\pm$1.58 & 78.76$\pm$2.15 & \textbf{79.61$\pm$0.65} & 83.03$\pm$1.01 & 87.26$\pm$1.15 & 81.59$\pm$0.63 \\
        CoTTA~\citep{cotta}
        & 74.18$\pm$0.35 & 78.04$\pm$0.15 & 56.92$\pm$0.51 & 62.83$\pm$0.29 & 83.59$\pm$0.18 & 86.89$\pm$0.08 & 73.74$\pm$0.12 \\
        SAR~\citep{sar}
        & 73.92$\pm$0.00 & 78.05$\pm$0.00 & 57.18$\pm$0.03 & 62.75$\pm$0.00 & 83.53$\pm$0.01 & 86.77$\pm$0.00 & 73.70$\pm$0.01 \\
        VPTTA~\citep{vptta}
        & 73.92$\pm$0.01 & 78.05$\pm$0.00 & 57.08$\pm$0.01 & 62.78$\pm$0.02 & 83.50$\pm$0.01 & 86.83$\pm$0.00 & 73.69$\pm$0.00 \\
        MoIE~\citep{xu2026moie}
        & \underline{85.06$\pm$4.25} & \underline{84.25$\pm$3.47} & \underline{82.14$\pm$9.59} & 71.89$\pm$6.29 & 84.63$\pm$4.67 & 85.27$\pm$6.35 & \underline{82.21$\pm$4.85} \\
        \hline
        \textbf{\ours{} (Ours)}
        & \textbf{86.56$\pm$0.23}\rlap{$^{*}$} & \textbf{86.34$\pm$1.25}\rlap{$^{*}$} & \textbf{83.41$\pm$2.69}\rlap{$^{*}$} & \underline{77.95$\pm$1.82} & \textbf{88.58$\pm$0.21}\rlap{$^{*}$} & \textbf{91.09$\pm$0.20}\rlap{$^{*}$} & \textbf{85.65$\pm$0.38}$^{*}$ \\
        \hline \hline
    }
  \end{minipage}
  \par\medskip
  \begin{minipage}[t]{\textwidth}
    \vspace{0pt}
    \centering
    {\footnotesize (b) HD (pixel) $\downarrow$\par}\smallskip
    \setlength{\tabcolsep}{1pt}
    \renewcommand{\arraystretch}{0.67}
    \mainresultpanel{%
        \hline \hline
        \multirow{2}{*}{Method} & \multirow{2}{*}{ISIC~\citep{isic2017}} & \multirow{2}{*}{BUSI~\citep{busi}} & \multicolumn{2}{c}{Fundus~\citep{refuge}} & \multirow{2}{*}{Polyp~\citep{polyp}} & \multirow{2}{*}{Prostate~\citep{promise12}} & \multirow{2}{*}{Overall} \\
        \cline{4-5}
        &  &  & Disc & Cup &  &  &  \\
        \hline
        SourceOnly
        & 25.75$\pm$0.00 & 18.21$\pm$0.00 & 38.15$\pm$0.00 & 31.36$\pm$0.00 & 12.08$\pm$0.00 & 7.69$\pm$0.00 & 22.21$\pm$0.00 \\
        \hline
        Tent~\citep{tent}
        & 25.23$\pm$0.12 & 17.86$\pm$0.26 & 38.25$\pm$0.20 & 31.58$\pm$0.12 & 11.24$\pm$0.13 & 8.41$\pm$0.51 & 22.10$\pm$0.13 \\
        GraTa~\citep{grata}
        & 25.88$\pm$0.07 & 18.96$\pm$0.31 & 38.89$\pm$0.43 & 31.28$\pm$0.13 & 11.58$\pm$0.07 & 9.01$\pm$0.82 & 22.60$\pm$0.22 \\
        MT~\citep{tarvainen2017mean}
        & 23.30$\pm$0.14 & 16.43$\pm$0.44 & 35.01$\pm$0.76 & 29.46$\pm$0.38 & \textbf{10.32$\pm$0.29} & \underline{6.37$\pm$0.37} & 20.15$\pm$0.24 \\
        SAM-TTA~\citep{wu2025sam}
        & 31.78$\pm$0.73 & 22.30$\pm$1.10 & 24.37$\pm$1.02 & \textbf{15.97$\pm$0.60} & 18.98$\pm$0.77 & 7.94$\pm$1.07 & 20.22$\pm$0.67 \\
        CoTTA~\citep{cotta}
        & 25.67$\pm$0.09 & 18.13$\pm$0.08 & 38.25$\pm$0.26 & 31.40$\pm$0.14 & 12.04$\pm$0.08 & 7.66$\pm$0.12 & 22.19$\pm$0.08 \\
        SAR~\citep{sar}
        & 25.74$\pm$0.00 & 18.22$\pm$0.01 & 38.06$\pm$0.03 & 31.31$\pm$0.00 & 12.05$\pm$0.01 & 7.72$\pm$0.00 & 22.18$\pm$0.01 \\
        VPTTA~\citep{vptta}
        & 25.74$\pm$0.01 & 18.21$\pm$0.01 & 38.14$\pm$0.03 & 31.37$\pm$0.03 & 12.08$\pm$0.01 & 7.70$\pm$0.01 & 22.21$\pm$0.01 \\
        MoIE~\citep{xu2026moie}
        & \underline{18.52$\pm$3.82} & \underline{14.86$\pm$2.59} & \textbf{16.99$\pm$11.87} & 21.73$\pm$5.29 & 13.58$\pm$3.22 & 10.95$\pm$8.29 & \underline{16.10$\pm$5.18} \\
        \hline
        \textbf{\ours{} (Ours)}
        & \textbf{18.16$\pm$0.36} & \textbf{13.58$\pm$1.24}\rlap{$^{*}$} & \underline{18.24$\pm$3.12} & \underline{17.71$\pm$1.60} & \underline{10.44$\pm$0.59} & \textbf{3.80$\pm$0.32}\rlap{$^{*}$} & \textbf{13.65$\pm$0.51}$^{*}$ \\
        \hline \hline
    }
  \end{minipage}
\end{table*}

We compare all evaluated methods across the six segmentation tasks in Table~\ref{tab:main-results}(a) and (b), which report DSC and HD, respectively.
The SourceOnly baseline exhibits limited segmentation performance across all tasks, indicating that the pre-trained universal model suffers from considerable distribution shift on the target tasks.
Single-domain TTA methods, including Tent, GraTa, MT, and SAM-TTA, adapt the model independently to each incoming sample and achieve moderate performance gains.
Cross-domain continual TTA methods, such as CoTTA, SAR, and VPTTA, produce results nearly identical to the SourceOnly baseline, as they assume that distribution shifts occur periodically between complete tasks and are therefore vulnerable to the complex shifts between task fragments.
MoIE attains certain performance improvements by dynamically allocating expert models according to the style characteristics of incoming data.
Nevertheless, these existing TTA methods still overlook the concurrent shifts in image appearance and segmentation objective across task fragments, limiting their adaptation effectiveness under the \titta{} scenario.
By contrast, \ours{} attains the best overall performance, improving the overall DSC by 3.44 percentage points and reducing the overall HD by 2.45 pixels relative to the second-best method.
This is because \ours{} simultaneously learns appearance- and objective-related representations tailored to each incoming image, effectively addressing the concurrent shifts across task fragments.

\begin{figure*}[!htbp]
  \centering
  \includegraphics[width=\textwidth]{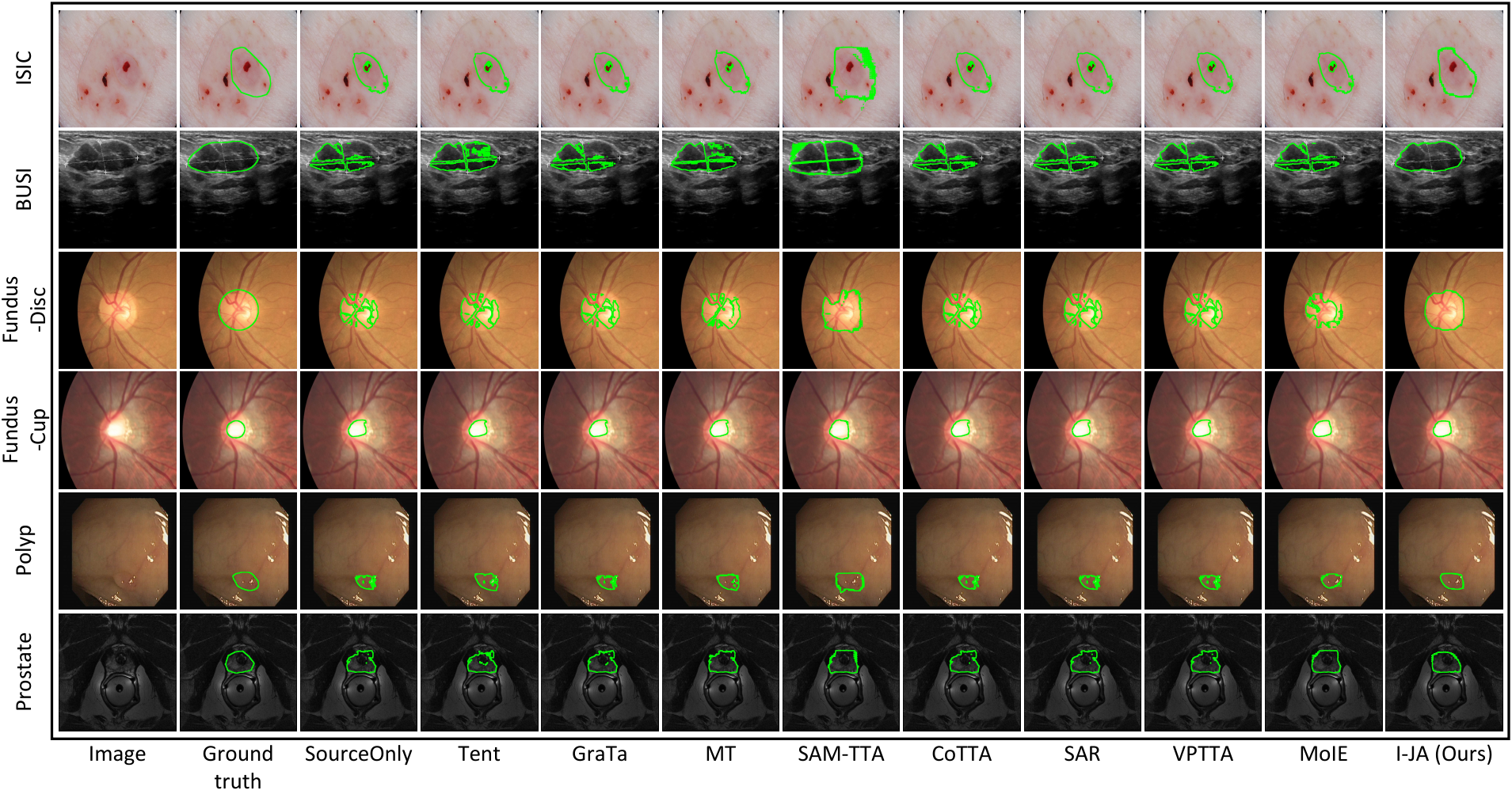}
  \caption{Qualitative comparison of the compared methods across six segmentation tasks. Green contours delineate the foreground regions.}
  \label{fig:seg-results}
\end{figure*}

Furthermore, as illustrated in Fig.~\ref{fig:seg-results}, the segmentation masks produced by \ours{} closely approximate the ground truth across all tasks.
In comparison, other methods tend to produce disconnected foreground regions (e.g., on the BUSI task) or introduce prominent false-positive areas (e.g., on the Polyp task).
These qualitative results further demonstrate the effectiveness of \ours{} in generating spatially coherent and accurate segmentation predictions.

\subsection{Detailed Analysis}

\subsubsection{Effectiveness of Each Module}
\label{subsubsec:module-ablation}

\begin{table*}[!htb]
  \centering
  \caption{Ablation study of different modules in \ours{} across six medical image segmentation tasks. $\mathcal{L}_c$ denotes the IoU confidence maximization loss, App-P and Obj-P denote appearance- and objective-aware perturbation consistency training, and ISPA denotes Image-Specific Prior Adapters. The best and second-best results are highlighted in \textbf{bold} and \underline{underlined}, respectively.}
  \label{tab:module-ablation}
  \renewcommand{\cellset}{%
    \renewcommand{\arraystretch}{0.648375}%
    \setlength{\extrarowheight}{0pt}%
    \nomakegapedcells
  }
  \newcommand{\ablationpanel}[1]{%
    \begingroup
    \footnotesize
    \begin{tabular*}{\linewidth}{@{\extracolsep{\fill}}l*{11}{c}@{}}#1\end{tabular*}%
    \endgroup
  }
  \begin{minipage}[t]{\textwidth}
    \vspace{0pt}
    \centering
    {\footnotesize (a) DSC (\%) $\uparrow$\par}\smallskip
    \setlength{\tabcolsep}{1pt}
    \renewcommand{\arraystretch}{0.648375}
    \ablationpanel{%
        \hline \hline
        \multirow{2}{*}{Method} & \multirow{2}{*}{$\mathcal{L}_c$} & \multirow{2}{*}{App-P} & \multirow{2}{*}{Obj-P} & \multirow{2}{*}{ISPA} & \multirow{2}{*}{ISIC~\citep{isic2017}} & \multirow{2}{*}{BUSI~\citep{busi}} & \multicolumn{2}{c}{Fundus~\citep{refuge}} & \multirow{2}{*}{Polyp~\citep{polyp}} & \multirow{2}{*}{Prostate~\citep{promise12}} & \multirow{2}{*}{Overall} \\
        \cline{8-9}
        &  &  &  &  &  &  & Disc & Cup &  &  &  \\
        \hline
        SourceOnly & -- & -- & -- & -- & 73.91 & 78.05 & 57.07 & 62.75 & 83.51 & 86.84 & 73.69 \\
        \hline
        A0 & \checkmark & -- & -- & -- & 82.71 & 85.00 & 70.52 & 66.21 & 88.93 & 89.50 & 80.48 \\
        A1 & \checkmark & \checkmark & -- & -- & 84.16 & 83.98 & 75.89 & 68.90 & \textbf{89.22} & 90.64 & 82.13 \\
        A2 & \checkmark & -- & \checkmark & -- & 84.38 & \underline{85.88} & 79.81 & 70.33 & 88.90 & \underline{91.13} & 83.41 \\
        A3 & \checkmark & \checkmark & \checkmark & -- & \underline{85.84} & 83.67 & \underline{82.81} & \underline{72.55} & \underline{89.16} & \textbf{91.74} & \underline{84.29} \\
        \hline
        \textbf{\ours{} (Ours)} & \checkmark & \checkmark & \checkmark & \checkmark & \textbf{86.56} & \textbf{86.34} & \textbf{83.41} & \textbf{77.95} & 88.58 & 91.09 & \textbf{85.65} \\
        \hline \hline
    }
  \end{minipage}
  \par\medskip
  \begin{minipage}[t]{\textwidth}
    \vspace{0pt}
    \centering
    {\footnotesize (b) HD (pixel) $\downarrow$\par}\smallskip
    \setlength{\tabcolsep}{1pt}
    \renewcommand{\arraystretch}{0.648375}
    \ablationpanel{%
        \hline \hline
        \multirow{2}{*}{Method} & \multirow{2}{*}{$\mathcal{L}_c$} & \multirow{2}{*}{App-P} & \multirow{2}{*}{Obj-P} & \multirow{2}{*}{ISPA} & \multirow{2}{*}{ISIC~\citep{isic2017}} & \multirow{2}{*}{BUSI~\citep{busi}} & \multicolumn{2}{c}{Fundus~\citep{refuge}} & \multirow{2}{*}{Polyp~\citep{polyp}} & \multirow{2}{*}{Prostate~\citep{promise12}} & \multirow{2}{*}{Overall} \\
        \cline{8-9}
        &  &  &  &  &  &  & Disc & Cup &  &  &  \\
        \hline
        SourceOnly & -- & -- & -- & -- & 25.75 & 18.21 & 38.15 & 31.36 & 12.08 & 7.69 & 22.21 \\
        \hline
        A0 & \checkmark & -- & -- & -- & 22.41 & \textbf{13.41} & 31.10 & 30.06 & \textbf{9.44} & 5.52 & 18.66 \\
        A1 & \checkmark & \checkmark & -- & -- & 22.02 & 14.95 & 28.08 & 27.20 & 10.02 & 4.55 & 17.80 \\
        A2 & \checkmark & -- & \checkmark & -- & 21.26 & 14.35 & 21.39 & 26.32 & 10.74 & 4.03 & 16.35 \\
        A3 & \checkmark & \checkmark & \checkmark & -- & \underline{19.10} & 15.82 & \underline{20.17} & \underline{24.13} & \underline{9.79} & \textbf{3.19} & \underline{15.37} \\
        \hline
        \textbf{\ours{} (Ours)} & \checkmark & \checkmark & \checkmark & \checkmark & \textbf{18.16} & \underline{13.58} & \textbf{18.24} & \textbf{17.71} & 10.44 & \underline{3.80} & \textbf{13.65} \\
        \hline \hline
    }
  \end{minipage}
\end{table*}

We validate each module of \ours{} in Table~\ref{tab:module-ablation}.
Specifically, 1) A0 incorporates only the IoU confidence maximization loss $\mathcal{L}_c$ into the SourceOnly baseline and employs naive low-rank adapters without injecting appearance or structural priors; 2) A1 and A2 further introduce appearance-aware and objective-aware perturbation consistency training on top of A0, respectively; 3) A3 simultaneously employs both types of perturbation consistency training; and 4) the full \ours{} further integrates ISPA.
Adding $\mathcal{L}_c$ alone (A0) improves the overall DSC by reducing prediction uncertainty through IoU confidence maximization.
Introducing either the appearance-aware perturbation (A1) or the objective-aware perturbation (A2) further enhances performance, as the model is encouraged to extract appearance-related or objective-related representations from incoming images.
Combining both perturbations (A3) yields a greater improvement than either perturbation alone. In this setting, the model simultaneously captures appearance- and objective-related representations from incoming images, thereby mitigating the concurrent shifts in image appearance and segmentation objective.
The full \ours{} with ISPA achieves the best overall performance, as the image-specific priors tailor the learned appearance- and objective-related representations to each incoming image, enabling the model to discriminate variations across incoming images and further alleviating the unforeseen inter-fragment shifts.

\subsubsection{Analysis of Perturbation Approach}
\label{subsubsec:perturbation-analysis}

\begin{figure}[!htbp]
  \centering
  \includegraphics[width=0.8\columnwidth]{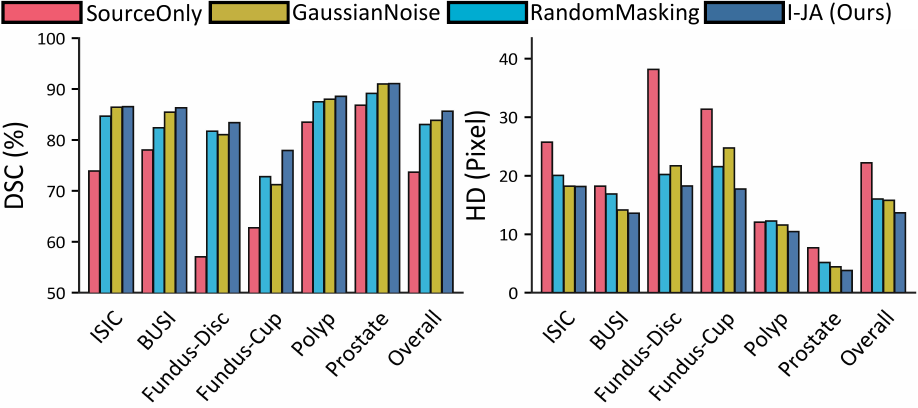}
  \caption{Comparison of different appearance- and objective-aware perturbation strategies across the six segmentation tasks.}
  \label{fig:perturbation-ablation}
\end{figure}

To validate the effect of different perturbation types, we replace the appearance-aware perturbation with random Gaussian noise applied to the image and the objective-aware perturbation with random image patch masking.
Fig.~\ref{fig:perturbation-ablation} compares these alternative strategies with the proposed ones across the six segmentation tasks.
Both replacements result in consistent performance degradation.
Directly adding random Gaussian noise to the image may corrupt the objective-related information, thereby hindering the learning of appearance-related representations.
Moreover, random masking may fail to cover regions associated with the segmentation objective and consequently cannot drive the model to learn effective objective-related representations.
In contrast, our method achieves the best performance, indicating that producing effective and oriented perturbations for appearance- and objective-related representations is essential for adequately acquiring the respective knowledge during adaptation.

\subsubsection{Feature Visualization of ISPA}
\label{subsubsec:ispa-feature-vis}

\begin{figure}[!htb]
  \centering
  \includegraphics[width=0.8\columnwidth]{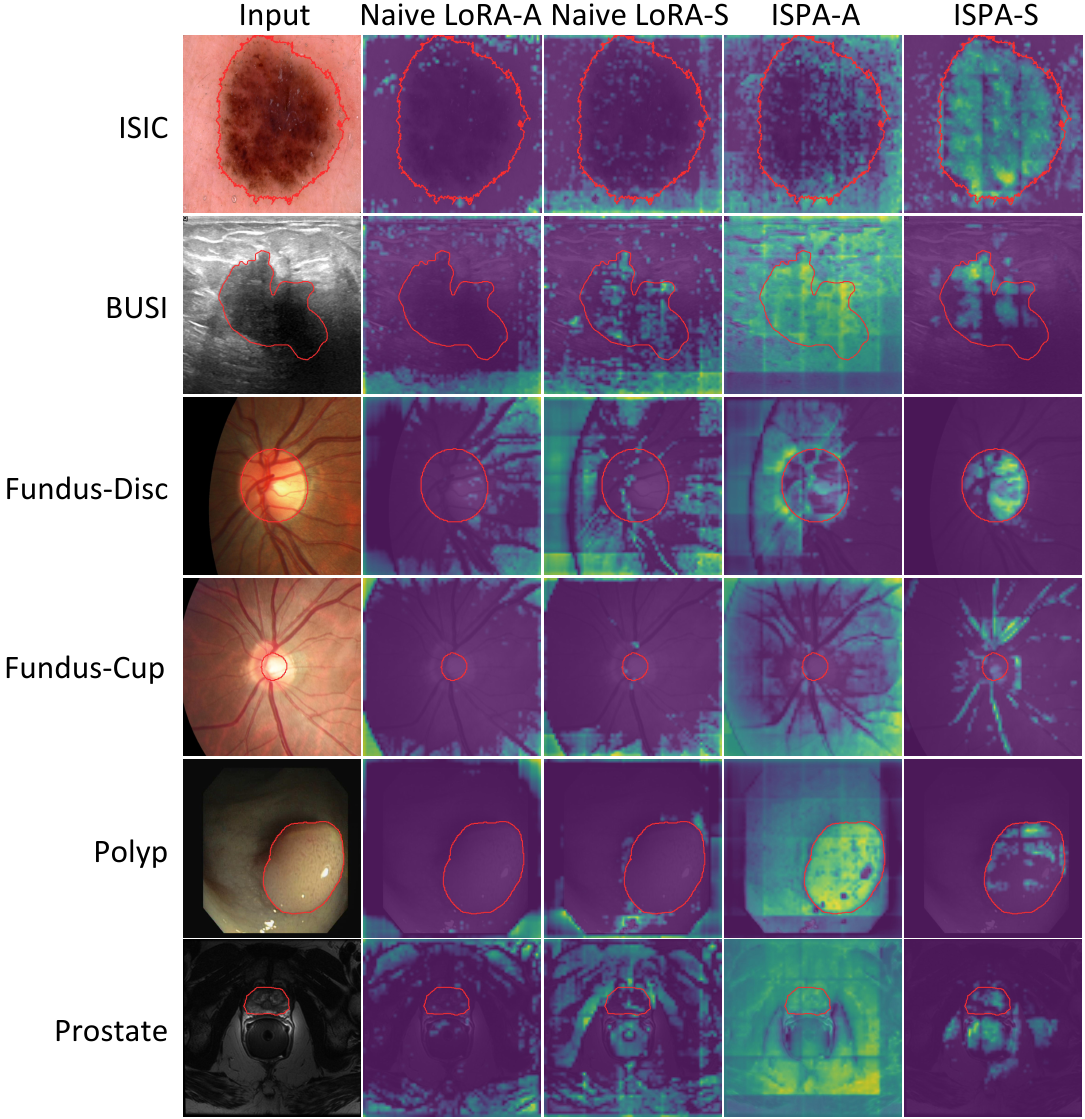}
  \caption{Comparison of image-specific feature representations learned by naive LoRA and Image-Specific Prior Adapters (ISPA). A and S denote the adapters in the appearance- and objective-aware perturbation consistency training branches, respectively. The red contour denotes the segmentation objective.}
  \label{fig:ispa-feature-vis}
\end{figure}

We employ Grad-CAM \citep{gradcam} to visualize the activation responses produced by the appearance-prior adapter and the structure-prior adapter in the last block of the image encoder.
We compare these activations with those of naive LoRA, which employs low-rank adapters on the appearance- and objective-aware perturbation consistency training branches without injecting appearance or structural priors.
As illustrated in Fig.~\ref{fig:ispa-feature-vis}, by tailoring the representations to each incoming image, the proposed ISPA extracts more discriminative representations from the frequently changing task fragments than naive low-rank adapters that do not incorporate image priors.
Naive low-rank adapters produce nearly indistinguishable appearance- and objective-related representations.
By contrast, the appearance-prior adapter primarily attends to global image regions, reflecting overall style characteristics such as illumination and contrast.
The structure-prior adapter focuses on local structures surrounding the segmentation objective (delineated by the red contour).
The results demonstrate that ISPA enables the model to capture variations in appearance- and objective-related features across incoming images. This helps mitigate the unforeseen concurrent shifts in both image appearance and segmentation objective and thus yields better performance.

\subsubsection{Computational Cost}
\label{subsubsec:computational-cost}

\begin{figure}[!htbp]
  \centering
  \includegraphics[width=0.7\columnwidth]{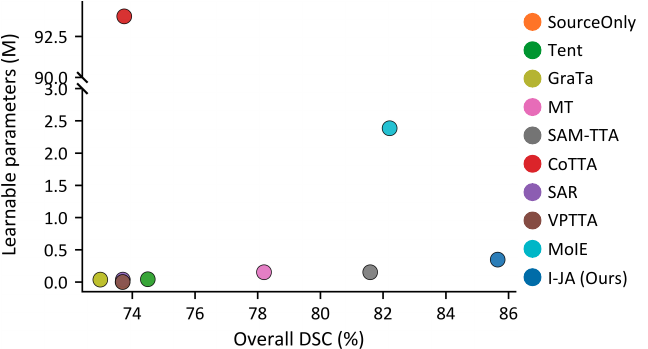}
  \caption{Computational cost of the compared methods in terms of the number of learnable parameters versus segmentation performance.}
  \label{fig:computational-cost}
\end{figure}

We compare the overall DSC and computational cost of all evaluated methods in Fig.~\ref{fig:computational-cost}.
As memory cost is a critical factor for universal models, we measure computational cost by the number of trainable parameters during adaptation.
Several TTA methods achieve moderate performance improvements but at a substantially higher computational cost.
For instance, MoIE maintains multiple expert models to handle incoming fragments, resulting in a considerably larger parameter count.
Conversely, methods with fewer trainable parameters, such as Tent and VPTTA, yield limited adaptation gains.
Although \ours{} introduces additional trainable parameters over the SourceOnly baseline due to the ISPA modules, it achieves the best overall DSC among all evaluated methods.
This result demonstrates that \ours{} attains the best trade-off between segmentation performance and computational cost.

\subsubsection{Effect of Data Stream Stability}

To evaluate the effect of data stream stability, i.e., the randomness in the length and arrival order of task fragments, we generate five test data streams for each value of the Dirichlet distribution parameter $\delta$, ranging from 0.01 to 10.
In the \titta{} setting, the distribution of fragment lengths varies across different $\delta$ values, resulting in different levels of task-transition randomness, as reported in Table~\ref{tab:different_delta}.
MT and SAM-TTA yield moderate yet stable improvements over SourceOnly, as they adapt independently to each individual sample.
In contrast, MoIE exhibits substantial performance fluctuations, with its overall performance dropping below the SourceOnly baseline at multiple $\delta$ values. Although MoIE accounts for appearance shifts between fragments, the unforeseen objective shifts still considerably degrade its performance.
By contrast, \ours{} consistently achieves the highest overall performance across all $\delta$ values.
These results demonstrate that \ours{} exhibits strong robustness to unforeseen concurrent shifts across various levels of data stream instability.

\begin{table}[!htbp]
  \centering
  \caption{Overall DSC and HD of different methods on test data streams under varying $\delta$ values. The best and second-best results are highlighted in \textbf{bold} and \underline{underlined}, respectively.}
  \label{tab:different_delta}
  \setlength{\tabcolsep}{2pt}
  \renewcommand{\arraystretch}{0.596842}
  \footnotesize
    \begin{tabular*}{\linewidth}{@{\extracolsep{\fill}}l*{8}{c}@{}}
      \hline \hline
      \multirow{2}{*}{Method} & \multicolumn{4}{c}{Overall DSC (\%) $\uparrow$} & \multicolumn{4}{c}{Overall HD (pixel) $\downarrow$} \\
      \cline{2-5} \cline{6-9}
      & $\delta=0.01$ & $\delta=0.1$ & $\delta=1$ & $\delta=10$
      & $\delta=0.01$ & $\delta=0.1$ & $\delta=1$ & $\delta=10$ \\
      \hline
      SourceOnly & 73.69 & 73.69 & 73.69 & 73.69 & 22.21 & 22.21 & 22.21 & 22.21 \\
      MT~\citep{tarvainen2017mean} & 78.05 & 77.95 & 78.20 & 78.28 & 20.32 & \underline{20.09} & 20.15 & 19.94 \\
      SAM-TTA~\citep{wu2025sam} & 81.07 & \underline{81.56} & 81.59 & \underline{81.89} & 19.28 & 20.46 & 20.22 & \underline{19.90} \\
      MoIE~\citep{xu2026moie} & \underline{84.19} & 72.87 & \underline{82.21} & 67.43 & \textbf{14.55} & 23.70 & \underline{16.10} & 28.24 \\
      \ours{} (Ours) & \textbf{85.51} & \textbf{85.90} & \textbf{85.65} & \textbf{86.01} & \underline{15.65} & \textbf{13.58} & \textbf{13.65} & \textbf{13.21} \\
      \hline \hline
    \end{tabular*}
\end{table}

\subsubsection{Analysis of Different Backbones}
\label{subsubsec:backbone-analysis}

\begin{table}[!htbp]
  \centering
  \caption{Segmentation performance comparison of different methods across segmentation backbones, measured by the Dice Similarity Coefficient (DSC, \%, higher is better). The best and second-best results within each backbone are highlighted in \textbf{bold} and \underline{underlined}, respectively.}
  \label{tab:backbone-robustness}
  \setlength{\tabcolsep}{1pt}
  \renewcommand{\arraystretch}{0.6175}
  \footnotesize
  \newcommand{\backbonerows}{%
      \hline \hline
      \multirow{2}{*}{Backbone} & \multirow{2}{*}{Method} & \multirow{2}{*}{ISIC~\citep{isic2017}} & \multirow{2}{*}{BUSI~\citep{busi}} & \multicolumn{2}{c}{Fundus~\citep{refuge}} & \multirow{2}{*}{Polyp~\citep{polyp}} & \multirow{2}{*}{Prostate~\citep{promise12}} & \multirow{2}{*}{Overall} \\
      \cline{5-6}
      &  &  &  & Disc & Cup &  &  &  \\
      \hline
      \multirow{5}{*}{SAM~\citep{kirillov2023segment}}
      & SourceOnly     & 73.91 & 78.05 & 57.07 & 62.75 & 83.51 & 86.84 & 73.69 \\
      & MT~\citep{tarvainen2017mean} & 81.07 & 80.80 & 65.92 & 65.53 & \underline{87.64} & \underline{88.25} & 78.20 \\
      & SAM-TTA~\citep{wu2025sam} & 80.81 & 80.05 & 78.76 & \textbf{79.61} & 83.03 & 87.26 & 81.59 \\
      & MoIE~\citep{xu2026moie} & \underline{85.06} & \underline{84.25} & \underline{82.14} & 71.89 & 84.63 & 85.27 & \underline{82.21} \\
      & \ours{} (Ours) & \textbf{86.56} & \textbf{86.34} & \textbf{83.41} & \underline{77.95} & \textbf{88.58} & \textbf{91.09} & \textbf{85.65} \\
      \hline
      \multirow{5}{*}{SAM-Med2D~\citep{cheng2023sammed2d}}
      & SourceOnly     & 89.52 & 84.63 & 90.24 & \underline{80.30} & \underline{89.05} & 86.57 & 86.72 \\
      & MT~\citep{tarvainen2017mean} & \underline{89.56} & 84.59 & 90.58 & 80.23 & 89.04 & 86.67 & 86.78 \\
      & SAM-TTA~\citep{wu2025sam} & 85.72 & 85.02 & 82.43 & 71.58 & 85.82 & 84.55 & 82.52 \\
      & MoIE~\citep{xu2026moie} & 89.14 & \underline{85.80} & \textbf{93.41} & 78.29 & 88.27 & \underline{87.35} & \underline{87.04} \\
      & \ours{} (Ours) & \textbf{90.03} & \textbf{87.05} & \underline{92.88} & \textbf{82.69} & \textbf{89.51} & \textbf{90.68} & \textbf{88.81} \\
      \hline \hline
  }
  \begin{tabular*}{\columnwidth}{@{\extracolsep{\fill}}ll*{7}{c}@{}}
    \backbonerows
  \end{tabular*}
\end{table}

To assess the generalizability of \ours{} across segmentation backbones, we replace the default SAM with SAM-Med2D \citep{cheng2023sammed2d}, which is pre-trained on over 4.6 million medical images with 19.7 million segmentation masks, as reported in Table~\ref{tab:backbone-robustness}.
Without adaptation, SAM-Med2D substantially surpasses the original SAM, owing to large-scale medical image pre-training.
Nevertheless, the three best-performing TTA methods on the SAM backbone, namely MT, SAM-TTA, and MoIE, achieve only marginal or even negative adaptation gains when applied to SAM-Med2D.
In contrast, \ours{} further improves the performance of SAM-Med2D from 86.72\% to 88.81\% in overall DSC.
This improvement is attributed to the ability of \ours{} to learn reliable appearance- and objective-related representations tailored to each incoming image.
These results indicate that a performance gap still exists when applying a model pre-trained on large-scale medical images to test data, and \ours{} can effectively bridge this gap utilizing only unlabeled test data.

\subsubsection{Analysis of Box Prompt Perturbation}
\label{subsubsec:box-perturbation}

\begin{figure}[!htb]
  \centering
  \includegraphics[width=0.85\columnwidth]{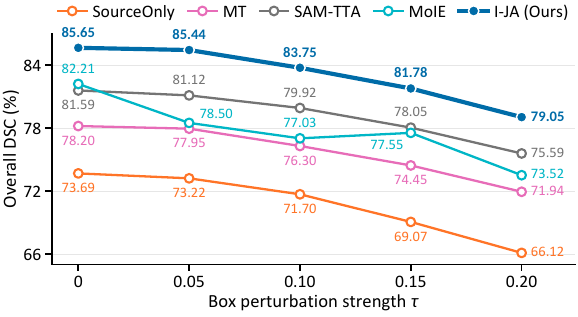}
  \caption{Overall DSC (\%) of SourceOnly, MT, SAM-TTA, MoIE, and \ours{} under box prompt perturbation of increasing strength $\tau$.}
  \label{fig:box-perturbation}
\end{figure}

In practical scenarios, the box prompts provided to the model are rarely as accurate as the oracle boxes derived from ground-truth masks.
We therefore evaluate \ours{} and the three best-performing TTA methods, namely MT, SAM-TTA, and MoIE, under box prompts with different levels of perturbation.
Specifically, given an oracle box $(x_{\min}, y_{\min}, x_{\max}, y_{\max})$ with width $w_{\mathrm{box}} = x_{\max} - x_{\min}$ and height $h_{\mathrm{box}} = y_{\max} - y_{\min}$, the perturbed box is $(x_{\min}+\eta_{x1},\, y_{\min}+\eta_{y1},\, x_{\max}+\eta_{x2},\, y_{\max}+\eta_{y2})$, where $\eta_{x1}, \eta_{x2} \sim \mathcal{U}(-\tau w_{\mathrm{box}}, \tau w_{\mathrm{box}})$, $\eta_{y1}, \eta_{y2} \sim \mathcal{U}(-\tau h_{\mathrm{box}}, \tau h_{\mathrm{box}})$, $\mathcal{U}(\cdot,\cdot)$ denotes the uniform distribution, and the perturbation strength $\tau$ is set to 0.05, 0.10, 0.15, and 0.20.
As shown in Fig.~\ref{fig:box-perturbation}, the performance of all methods decreases as the perturbation strength increases, indicating that imperfect box prompts degrade segmentation quality.
Nevertheless, \ours{} consistently outperforms existing TTA methods across all perturbation strengths, demonstrating that it still effectively adapts the model to incoming test data even under imperfect box prompts.
This can be attributed to the fact that \ours{} focuses on learning image-specific appearance- and objective-related features, which are independent of the box prompt and provide contextual cues to delineate the segmentation objective when the box is inaccurate.

\FloatBarrier

\section{Discussion and Conclusion}
\label{sec:discussion}

Universal segmentation models are developed to address diverse tasks across varying imaging modalities and segmentation objectives.
Training such models typically requires aggregating large-scale data from numerous clinical institutions, which is often impractical due to stringent data-sharing policies across institutions.
Consequently, when deploying the model to an institution absent from the training data, it may suffer performance degradation due to the distribution shift between the training and local data.
To bridge this gap, we propose a Task-Interleaved Test-Time Adaptation (\titta{}) framework, i.e., Image-specific Joint Adaptation (\ours{}), which enables the model to perform self-learning on unlabeled test data from the local institution arriving as random fragments from heterogeneous segmentation tasks.
To overcome the unforeseen concurrent shifts in both image appearance and segmentation objective across task fragments, \ours{} learns appearance- and objective-related representations tailored to each incoming image.
This enables the model to comprehend the distributional discrepancies in image appearance and segmentation objective among the incoming data and adapt effectively to diverse task fragments.
Experiments across six tasks show that \ours{} surpasses compared TTA methods in mitigating unforeseen shifts in both image appearance and segmentation objectives.

The proposed Joint Perturbation Consistency Training (JPCT) module enables the model to acquire appearance- and objective-related knowledge from incoming images, achieving effective improvement after adaptation under concurrent appearance and objective shifts, as evidenced in Sec.~\ref{subsubsec:module-ablation} and~\ref{subsubsec:perturbation-analysis}.
This stems from producing effective and oriented perturbations.
For instance, the appearance-aware perturbation disrupts appearance characteristics while largely preserving objective-related information.
Such targeted perturbations compel the model to recover the perturbed appearance knowledge from the unperturbed context, thereby acquiring corresponding appearance representations.
Furthermore, Image-Specific Prior Adapters (ISPA) embed image-specific appearance and structural priors into the model.
This ensures that the learned appearance- and objective-related representations are tailored to each incoming image and remain distinguishable across images, as evidenced in Sec.~\ref{subsubsec:module-ablation} and~\ref{subsubsec:ispa-feature-vis}.
ISPA enables the model to perceive variations in image representations across task fragments and comprehend the underlying distribution shifts.
This facilitates effective adaptation under unforeseen concurrent shifts.

After applying \ours{}, the general-purpose model SAM achieves an overall DSC of 85.65\% across the six segmentation tasks, approaching the 86.72\% attained by SAM-Med2D, as demonstrated in Sec.~\ref{subsubsec:backbone-analysis}.
Notably, SAM-Med2D is trained with full supervision on over 4.6 million medical images with 19.7 million segmentation masks, while our adaptation process relies solely on unlabeled test data.
Moreover, \ours{} further improves SAM-Med2D from 86.72\% to 88.81\% in overall DSC.
This indicates that a performance gap on test data persists even for models trained on large-scale medical image datasets, and that \ours{} can further enhance segmentation performance on such data.
In addition, compared with other TTA methods, \ours{} achieves the best overall performance while maintaining relatively low computational cost, as shown in Sec.~\ref{subsubsec:computational-cost}.

In our experiments, we follow the evaluation protocol of prior work \citep{ma2024segment} and employ oracle bounding boxes derived from ground-truth masks as the input prompts, since point prompts have been reported to be unstable under low contrast or ambiguous boundaries.
The oracle bounding box specifies the task objective but does not leak pixel-level segmentation supervision.
Since oracle boxes are rarely available in practice, we further verify that \ours{} still effectively adapts the pre-trained universal model to incoming test data under imperfect box prompts, as shown in Sec.~\ref{subsubsec:box-perturbation}.
However, even imperfect box prompts require clinicians to manually identify the target region and draw a bounding box for each image.
A more natural and less labor-intensive approach is to leverage natural language descriptions to specify the region of interest, thereby driving the model to perform segmentation without explicit box annotation \citep{zhao2025large,carion2026sam}.
In future work, we plan to extend our framework to text-guided universal segmentation models and investigate \titta{} in a text-prompted setting.

\section*{Funding}
This work was supported by the Noncommunicable Chronic Diseases-National Science and Technology Major Project (2023ZD0501806), as well as the Chifeng Regional Collaborative Innovation Platform Technology Project (No. 2022sj001).

\section*{Data and code availability}
The public datasets analyzed in this study remain subject to their original access conditions and licenses, and no original medical images are redistributed with this article. The main text reports the key data-curation criteria, experimental settings, and results supporting the findings. Source code and instructions for accessing the datasets are available at \url{https://anonymous.4open.science/r/I-JA-C175}.

\bibliographystyle{elsarticle-num-first10}
\bibliography{references}

\end{document}